\documentclass[sigconf,balance=false]{acmart}

\usepackage{booktabs}
\usepackage{multirow}
\usepackage{amsmath}
\usepackage{amsfonts}
\usepackage{graphicx}
\usepackage{xcolor}
\colorlet{revisionblue}{blue}
\providecommand{\revisioncolor}{black}
\colorlet{blue}{\revisioncolor}
\usepackage{colortbl}
\usepackage{placeins}
\definecolor{offlinered}{HTML}{C44E52}
\definecolor{onlineblue}{HTML}{4C72B0}
\definecolor{globalgreen}{HTML}{55A868}
\usepackage{enumitem}
\usepackage{algorithm}
\usepackage{algpseudocode}
\algrenewcommand\algorithmicrequire{\textbf{Input.}}
\algrenewcommand\algorithmicensure{\textbf{Output.}}
\algrenewcommand\alglinenumber[1]{\scriptsize #1.}

\AtBeginDocument{}

\setcopyright{cc}
\setcctype{by}
\copyrightyear{2027}
\acmYear{2027}
\acmDOI{10.1145/3862868.3871650}
\acmISBN{979-8-4007-3134-1/2027/08}
\acmConference[KDD 2027]{Proceedings of the 33rd ACM SIGKDD Conference on Knowledge Discovery and Data Mining V.1}{August 1--5, 2027}{San Jose, CA, USA.}
\acmBooktitle{Proceedings of the 33rd ACM SIGKDD Conference on Knowledge Discovery and Data Mining V.1 (KDD 2027), August 1--5, 2027, San Jose, CA, USA}
\newcommand{\method}{\textsc{OCAP}}
\newcommand{\ie}{\emph{i.e., }}

\title{OCAP: Online Collaborative Adapter Personalization for Mental-Health Monitoring}

\author{Zhuoxuan~Huang}
\authornote{Equal contributions.}
\affiliation{%
  \institution{Singapore University of Technology and Design}
  \city{Singapore}
  \country{Singapore}
}
\email{zhuoxuan\_huang@sutd.edu.sg}

\author{Huigui~Yan}
\authornotemark[1]
\authornote{Corresponding author.}
\affiliation{%
  \institution{Xi'an University of Technology}
  \city{Xi'an}
  \state{Shaanxi}
  \country{China}
}
\email{rocky\_yhg@xaut.edu.cn}

\author{Yingpeng~Du}
\affiliation{%
 \institution{Nanyang Technological University}
 \city{Singapore}
 \country{Singapore}
 }
 \email{dyp1993@pku.edu.cn}

\author{Dianlong~You}
\affiliation{%
  \institution{Yanshan University}
  \city{Qinhuangdao}
  \state{Hebei}
  \country{China}
  }
\email{youdl@ysu.edu.cn}

\author{Haiyang Geng}
\affiliation{%
  \institution{Lyncia Lab}
  \city{Shanghai}
  \country{China}
  }
\email{genghaiyang@lyncia.ai}

\author{Zhu~Sun}
\affiliation{%
  \institution{Singapore University of Technology and Design}
  \city{Singapore}
  \country{Singapore}
  }
\email{zhu\_sun@sutd.edu.sg}

\renewcommand{\shortauthors}{Zhuoxuan Huang et al.}

\begin{document}

\begin{abstract}
Mental-health monitoring uses sensor behavioral data to infer users' mental-health states and support timely intervention.
As these data arrive continuously and their links to mental-health states may change, online learning is better suited to timely personalization than conventional fixed offline methods.
However, online personalized mental-health monitoring faces a \textbf{low-evidence personalization dilemma}: new users have only limited personal data, making reliable personalization difficult.
To alleviate it, we propose Online Collaborative Adapter Personalization (\method).
First, we build it on a backbone--adapter architecture with a shared backbone and one lightweight personalized adapter for each user.
The backbone learns common associations between sensed behaviors and mental-health states, while each adapter learns user-specific associations.
Then, since gradient directions directly capture individual learning needs and provide a reliable signal for measuring user similarity, we propose a \textbf{gradient-based grouping} approach.
Adapters in each group are merged into a group adapter, allowing users to learn from similar users throughout the online stream
instead of relying only on personal data.
Moreover, given that data streams arrive asynchronously and continuously affect users' mental-health states, we introduce a \textbf{dynamic user reassignment} strategy to prevent prior groupings from becoming outdated.
Finally, extensive experiments on two real-world datasets verify the effectiveness of \method.
Our code is available on \url{https://github.com/zelo2/OCAP}.
\end{abstract}


\makeatletter
\let\originalfnsymbol\@fnsymbol
\def\@fnsymbol#1{\ifcase#1\relax\or\originalfnsymbol{2}\or\originalfnsymbol{1}\else\originalfnsymbol{#1}\fi}
\maketitle
\let\@fnsymbol\originalfnsymbol
\makeatother

\section{Introduction}
\label{sec:intro}
Recently, advanced smartphones and wearable devices have provided a low-burden way to continuously capture users' behaviors, including sleep, phone interaction, and daily activity~\cite{mohr2017,shen2025,chowdhury2025}.
These behavioral data enable personalized mental-health monitoring, which infers users' mental-health states to support timely detection and intervention~\cite{feng2026personalization,mullick2024,timmons2025}.
The key of accurate mental-health monitoring lies in \textbf{reliable personalization}, since the same sensed behavior can indicate different mental-health states for different users.
Therefore, existing studies have built personalized classifiers ~\cite{xu2021leveraging,chowdhury2025}, and added individual random effects to random-forest models~\cite{lewis2023mixed} for personalization.

\begin{figure}[t]
\setlength{\abovecaptionskip}{4pt}
\centering
\includegraphics[width=\linewidth]{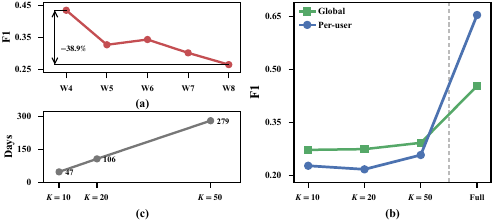}
\caption{(a) Performance of a frozen \textcolor{offlinered}{offline} model. We chronologically split CES dataset into eight windows (W), and this mode is trained on W1--W2, tuned on W3, and frozen for testing performance on W4--W8. (b) Online learning-based model performance, where the \textcolor{globalgreen}{global} setting trains one model for \textcolor{globalgreen}{all} users, the \textcolor{onlineblue}{per-user} setting trains one model for \textcolor{onlineblue}{each} user, $K$ is the number of earliest observations evaluated per user, and full means the full data stream. (c) Median days required to collect the first $K$ observations from a user.}

\Description{On CES, the frozen model's F1 drops by 38.9 percent from W4 to W8. The global online model leads with few observations, but the per-user model leads over the full stream. Users take a median of 47, 106, and 279 days to reach 10, 20, and 50 observations, respectively.}
\label{fig:intro-diagnostics}
\end{figure}

Despite effectiveness, these methods follow an offline learning paradigm, which trains models on fixed historical data and remains unchanged after deployment.
This paradigm fails to handle the streaming characteristic of sensor data, struggling to adapt to evolving behavioral patterns and mental-health states, and leading to degraded performance over time.
As shown in Figure~\ref{fig:intro-diagnostics}(a), we train an offline learning-based model on the College Experience Study (CES) dataset~\cite{nepal2024}.
The clear performance drop shows that \textbf{associations between sensed behaviors and mental-health states change over time, so a model trained once and kept fixed can become outdated.}
Although offline models can be retrained with recent data, the cost of training and deployment delays adaptation to behavioral changes and may reduce the reliability of timely monitoring.

Instead, \textbf{online learning enables timely adaptation through a predict-then-update process.}
It predicts with the current model and updates the model whenever the corresponding label becomes available.
This continual adaptation allows the model to track evolving associations between sensed behaviors and mental-health states without waiting for periodic retraining and redeployment, making it well suited to streaming sensor data.
While applying online learning to this task is non-trivial.
Figure~\ref{fig:intro-diagnostics}(b) compares the same online model under the global and per-user settings. When users have only a few personal observations (\ie in the low-evidence stage), the per-user setting underperforms the global setting. As more personal observations accumulate, the per-user setting eventually outperforms the global setting over the full stream. This reveals that \textbf{personalization is important for mental-health monitoring, but reliable personalization are difficult to achieve when personal data is limited.} 
Furthermore, Figure~\ref{fig:intro-diagnostics}(c) shows that collecting enough data for personalization requires a long time. In this case, personalized mental-health monitoring task is facing a practical yet challenging question: \textit{How can we achieve reliable personalized mental-health monitoring when personal data is limited}? We define it as \textbf{\textit{low-evidence personalization dilemma}}.

To alleviate it, an intuitive idea is following collaborative filtering~\cite{he2020lightgcn} to identify similar users for grouping and use the group members' information to support personalization.
However, directly applying this idea to mental-health monitoring faces two problems:
(1) directly calculating user similarity from raw behavioral features is unreliable.
For example, low mobility may indicate elevated depressive symptoms for a normally active user, but it may simply reflect the usual routine of a user who is consistently less mobile.
(2) grouping users via static similarity is unreliable since user data arrive asynchronously, and their mental-health state may change overtime.
Therefore, we need a user-grouping method that \textbf{accurately reflects user similarity} and \textbf{dynamically updates user groups as new data arrive} to address the above two problems, respectively.

To implement this idea, we propose \textbf{O}nline \textbf{C}ollaborative \textbf{A}dapter \textbf{P}ersonalization (\method) for personalized mental-health monitoring.
First, motivated by the importance of reliable personalization, \method\ adopts a backbone--adapter predictive architecture with a shared backbone and one lightweight user-specific adapter for each user.
The shared backbone learns common associations between sensed behaviors and mental-health states, while each adapter continuously learns the associations specific to its user.
Then, to address problem (1), we propose \textbf{gradient-based grouping}. Gradients act as a representation of a user's specific learning needs.
\textcolor{blue}{The direction of a gradient describes how the model needs to learn from the corresponding data, and gradient-based similarity has been used to estimate task or client affinity~\cite{fifty2021,li2024,sattler2021}.}
We group users with similar gradient directions and combine their adapters, ensuring that users with sparse data can effectively learn from their group members.
Furthermore, to address problem (2), we introduce a \textbf{dynamic user reassignment} mechanism to handle the temporal evolution of mental-health states. By periodically evaluating each user's recent behavioral data against all existing group adapters, this strategy migrates a user to a new group whenever an alternative adapter demonstrates a superior empirical fit. This process ensures the grouping results remaining up-to-date as new data arrive.
Finally, extensive experiments on two real-world datasets demonstrate the effectiveness of \method.
In particular, \method\ achieves state-of-the-art performance across multiple metrics on the CES dataset and improves F1 by 9.3\% over the strongest online baseline.

In summary, our contributions include:
\begin{itemize}[leftmargin=*,nosep]
    \item We identify the \textit{\textbf{low-evidence personalization dilemma}} in online personalized mental-health monitoring, where personalization is essential but difficult to achieve reliably because each user has limited personal data.
    \item We propose \method, which addresses this dilemma through gradient-based user grouping, adapter sharing, and dynamic user reassignment. To the best of our knowledge, it is the first online learning framework for mental-health monitoring.
    \item We conduct extensive experiments on two real-world datasets, the results of which verify the effectiveness of \method.
\end{itemize}

\section{Related Work}
\label{sec:related}

\subsection{Mental-Health Monitoring}
Passive sensing uses smartphones and wearable devices to collect behavioral signals with little user effort, providing a practical foundation for continuous mental-health monitoring~\cite{mohr2017,shen2025}.
Activity, sleep, mobility, phone interaction, speech, and surrounding context have been studied as behavioral markers of stress, depression, anxiety, and well-being~\cite{sameh2025,yang2024}.
Longitudinal studies further show that these signals can characterize changes in mental health over weeks, months, and years~\cite{nepal2024,stamatis2024}.
Recent work also combines passive sensing with interpretable and multimodal learning to predict mental-health risks from behavioral patterns~\cite{chowdhury2025,kadirvelu2026}.
Population-level models learn common behavior--state relationships across users~\cite{adler2022,chowdhury2025,kadirvelu2026}, whereas personalized models incorporate user-specific histories or effects~\cite{xu2021leveraging,lewis2023mixed,mullick2024,timmons2025}.
Existing studies show that personalization better captures how an individual's sensed behaviors relate to their mental-health state~\cite{xu2021leveraging,timmons2025}.
The available observations are sparse, noisy, and multimodal~\cite{mullick2024}.
In contrast, models trained in one population or period often generalize poorly to other users and studies~\cite{adler2022,akre2024}.
However, most mental-health monitoring methods are trained offline on fixed historical data.
They cannot update immediately as new behavioral data arrive, motivating online learning for timely mental-health monitoring.

\subsection{Online Learning}
Online learning follows a predict-then-update protocol, using newly available feedback to adapt a model as the data stream evolves~\cite{sulaiman2025,yan2026}.
To adapt model capacity online, {HBP} combines predictions from classifiers at different network depths and adjusts their weights according to their prediction losses~\cite{sahoo2018odl}.
When the stream is class-imbalanced, {KOIL} optimizes AUC and maintains a fixed-size support-vector buffer for each class~\cite{hu2015koil}.
{I\textsuperscript{2}DS} handles class imbalance and missing features jointly by selecting informative features and dynamically adjusting misclassification costs~\cite{you2023oli2ds}.
{IFL} addresses missing features and labels by updating estimates of feature informativeness and using label confidence to control the influence of unlabeled examples~\cite{you2024olifl}.
Related work on online continual learning uses adaptive layer freezing and frequency-based sampling to reduce update costs~\cite{seo2025} and explores parameter merging and regularization to retain earlier knowledge as new data arrive~\cite{qiu2026,zhou2026}.
Despite these advances, existing methods mainly learn one model from a single stream.
Personalized mental-health monitoring instead requires user-specific models and sharing among similar users under limited personal data.

\section{Preliminary}
In this section, we first formulate the personalized mental-health monitoring task. Then, we introduce our empirical findings, which motivate the design of our \method.

\subsection{Task Formulation}
\label{sec:task-formulation}
Let $\mathcal U$ be the set of users. Their behavioral data and mental-health labels arrive asynchronously as data triplets, forming the full \textbf{data stream} $\mathcal S=\{(x_t,u_t,y_t)\}_{t=1}^{T}$. At time $t$, $x_t\in\mathbb R^d$ is the input data of user $u_t$ and contains $d$ behavioral features derived from passive smartphone and wearable sensing, such as sleep, mobility, physical activity, and phone interaction. The binary label $y_t$ represents the user's mental-health state, where $y_t=1$ denotes the risk state and $y_t=0$ denotes the non-risk state. In the experiments, the risk state is defined as elevated depressive symptoms derived from the self-reported assessment in each dataset. The model can use only the previous data triplets in $\mathcal H_{t-1}=\{(x_i,u_i,y_i)\mid i<t\}$. Based on these concepts, we can define our task as follows.

\textbf{Definition 1 (Personalized mental-health monitoring task).}
Given $(x_t,u_t)$ and $\mathcal H_{t-1}$, the personalized mental-health monitoring task aims to predict the mental-health state of user $u$ at time $t$, denoted as $\hat y_t\in\{0,1\}$.

\subsection{Dataset Analysis}
\label{sec:dataset-characteristics}
\begin{figure}[!t]
\setlength{\abovecaptionskip}{4pt}
\centering
\includegraphics[width=\columnwidth]{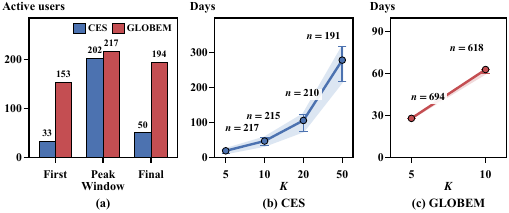}
\caption{Dataset analysis for the CES and GLOBEM datasets. (a) Active users in the earliest window (First), the window with the most active users (Peak), and the latest window (Final). (b--c) Median days required to collect the first $K$ data; shaded areas and error bars show the interquartile range, and $n$ denotes the number of users reaching each $K$.}
\Description{Three-panel dataset analysis. The first panel compares active-user counts across representative temporal windows. The second and third panels show the time required for users to accumulate evidence in CES and GLOBEM.}
\label{fig:dataset-analysis}
\end{figure}

\textcolor{blue}{We analyze mental-health monitoring data to explore how asynchronously user data arrive and how long each user needs to accumulate personal evidence.} We select two representative mental-health monitoring datasets, CES~\cite{nepal2024} and GLOBEM~\cite{xu2022globem}. CES collected daily smartphone sensing data on mobility, physical activity, sleep, phone interaction, and social context, together with repeated PHQ-4 assessments from 2017 to 2022. GLOBEM collected daily smartphone and Fitbit sensing data on location, screen use, calls, nearby Bluetooth devices, physical activity, and sleep, together with weekly PHQ-4 assessments from 2018 to 2021. The results are shown in Figure~\ref{fig:dataset-analysis}.

\begin{figure*}[t]
\setlength{\abovecaptionskip}{4pt}
\centering
\includegraphics[width=\textwidth]{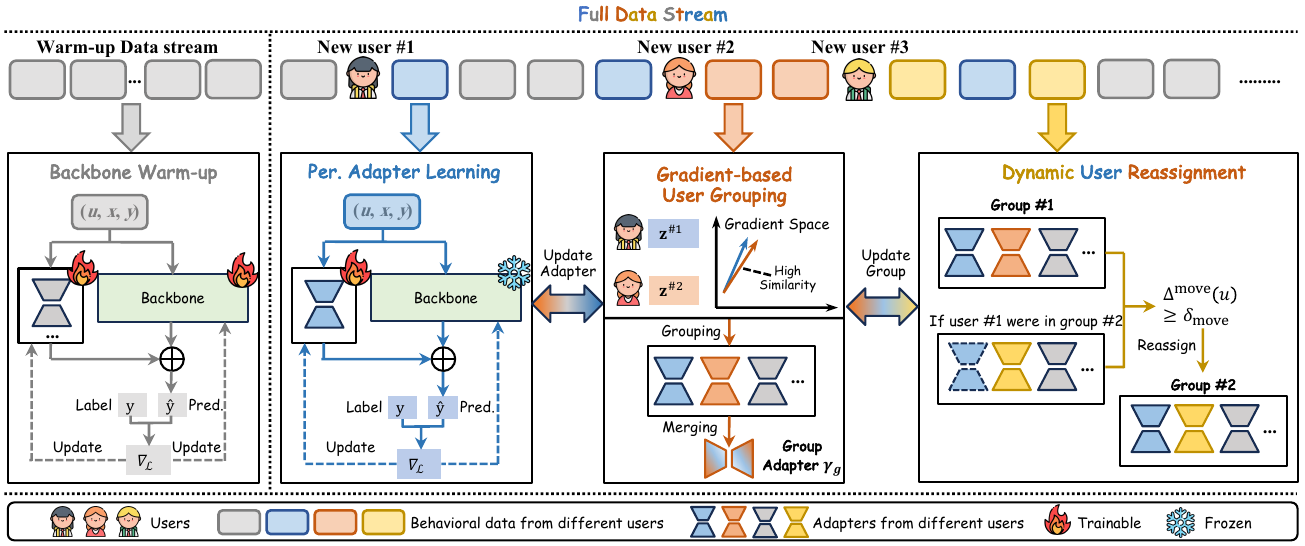}
\caption{Overall framework of \method. As behavioral data from different users arrive asynchronously in the data stream, \method\ processes them from left to right. The two leftmost blocks show backbone warm-up and personalized adapter learning in the basic architecture (Section~\ref{sec:basic-architecture}). Gradient-based grouping compares users through the gradients produced while learning from their data and merges the adapters of similar users into a group adapter (Section~\ref{sec:gradient-grouping}). Dynamic user reassignment moves a user when another group adapter better fits the user's recent data (Section~\ref{sec:dynamic-reassignment}).}
\Description{The framework first trains a shared backbone during warm-up and then freezes it while updating a personal adapter for each user. Users are grouped according to their gradient-based representations, their adapters are merged into group adapters, and dynamic user reassignment updates the groups as new data arrive.}
\label{fig:ocap-framework}
\end{figure*}

{Figure~\ref{fig:dataset-analysis}(a) shows that the number of active users changes across different windows in both datasets, demonstrating that users arrive asynchronously. Figures~\ref{fig:dataset-analysis}(b--c) demonstrate that accumulating the first $K$ records for a given user takes an increasingly longer time, and fewer users manage to reach larger values of $K$. \textbf{Overall, mental-health monitoring datasets have two common characteristics. Users provide data at different times, and each user needs a long time to accumulate enough personal data.}}

\subsection{Relation Across Users and Groups}
\label{sec:user-relation-analysis}
{Here, we investigate whether identifying similar users is beneficial for mental-health monitoring. As previously discussed, absolute values of raw behavioral features $x$ can be misleading, as they fail to consistently reflect a user's true mental-health state. Therefore, we incorporate the ground-truth label $y$ to construct a personalized relation profile, which explicitly captures the behavioral differences that a user exhibits between risk and non-risk states. Specifically, given user $u$, the relation profile $\mathbf{r}_u$ is defined as:}
\begin{equation}
\mathbf r_u=\mathbb{E}[\tilde{x}\mid y=1,u]-\mathbb{E}[\tilde{x}\mid y=0,u],
\label{eq:relation-profile}
\end{equation}
\noindent where $\tilde{x}\in\mathbb R^d$ is the normalized behavioral data and $\mathbb{E}$ is the mean over user $u$'s records with the given label. \textcolor{blue}{The first term represents user $u$'s average behavior in the risk state, and the second represents the average in the non-risk state. Their difference removes the user's general behavioral baseline and retains the behavioral change associated with mental-health risk.}

\textcolor{blue}{For CES~\cite{nepal2024}, we standardize the relation profiles, apply PCA, and use KMeans to form three groups.} \textbf{Mean similarity} compares each user profile with the overall mean profile. \textbf{Intra-group similarity} compares user profiles within the same group. \textbf{Inter-group similarity} compares the mean profiles of different groups. \textcolor{blue}{As a result, the mean similarity is $0.197$, intra-group similarity is $0.497$, and inter-group similarity is $-0.255$. These indicate that user heterogeneity has a clear group structure, with similar behavior--state relationships within groups and distinct or opposing relationships across groups. Sharing across all users may mix conflicting patterns, whereas sharing within groups of similar users can transfer useful information while preserving personalization.} Overall, the results support \textbf{\method's idea of using similar users to alleviate the low-evidence problem.} It is noted that the above analysis cannot be applied to the prediction phase, as this calculation requires ground-truth labels, which are inaccessible during prediction.

\section{Methodology}
\label{sec:method}

Figure~\ref{fig:ocap-framework} illustrates the overall framework of \method. To achieve reliable personalization when personal data is limited, we first build a basic architecture consisting of a shared backbone and personalized adapters (Section~\ref{sec:basic-architecture}). Then, we introduce gradient-based grouping to share information among users with similar learning needs (Section~\ref{sec:gradient-grouping}). Finally, to handle the temporal evolution of mental-health states, we introduce a dynamic user reassignment mechanism (Section~\ref{sec:dynamic-reassignment}).

\subsection{Basic Architecture}
\label{sec:basic-architecture}

\textcolor{blue}{Following parameter-efficient adaptation~\cite{hu2022lora}, \method{} organizes training into backbone warm-up and continual adapter learning. During warm-up, it trains a shared backbone together with lightweight adapters. After warm-up, the backbone is frozen to preserve common behavioral representations, while the adapters continue to learn personalized associations from the incoming stream. Each user $u\in\mathcal U$ has a personal adapter $\tau_u$, and each current group $g\in\mathcal G_{t-1}$ has a group adapter $\gamma_g$. At time $t-1$, the backbone, the current user's personal adapter, and the group adapter have parameters $\Theta_{t-1}^{b}$, $\Theta_{t-1}^{\tau_{u_t}}$, and $\Theta_{t-1}^{\gamma_g}$, respectively. An adapter-routing function $\pi$ selects $\tau_{u_t}$ when $u_t$ is ungrouped and $\gamma_g$ when $u_t\in g$.}

Given this architecture, \method{} processes each arriving data triplet through prediction and learning. At time $t$, the data triplet $(x_t,u_t,y_t)$ arrives. Using the model state at $t-1$, the shared backbone and the adapter selected by $\pi$ produce
\begin{equation}
\hat y_t=
f\!\left(
x_t\mid
\Theta_{t-1}^{b},
\Theta_{t-1}^{\pi(u_t,\mathcal G_{t-1})}
\right),
\label{eq:routed-prediction}
\end{equation}
where $f$ is the prediction function formed by the shared backbone and the selected adapter. Once the true label $y_t$ is observed, we compute the weighted focal loss~\cite{lin2017focal}
\begin{equation}
\mathcal L_t=-w_{y_t}(1-p_t)^{\gamma}\log p_t,
\label{eq:classification-loss}
\end{equation}
where $p_t$ is the probability assigned to the true class by the training logits, $w_{y_t}$ is the weight for that class, and $\gamma$ is the focusing parameter. This loss drives the backbone warm-up and adapter learning described below.

\textbf{Backbone Warm-up.}
Let $T_{\mathrm{warm\text{-}up}}$ denote the number of initial data triplets used to train the shared backbone. Based on $\mathcal L_t$, its parameters are updated as
\begin{equation}
\Theta_t^{b}
=
\begin{cases}
\Theta_{t-1}^{b}-\eta\nabla_{\Theta_{t-1}^{b}}\mathcal L_t,
& t\le T_{\mathrm{warm\text{-}up}},\\
\Theta_{t-1}^{b},
& t>T_{\mathrm{warm\text{-}up}}.
\end{cases}
\label{eq:backbone-update}
\end{equation}
where $\eta>0$ is the learning rate. After $T_{\mathrm{warm\text{-}up}}$ data triplets, the backbone is frozen, and the remaining data are used for personalized adapter learning.

\textbf{Personalized Adapter Learning.}
 \textcolor{blue}{Unlike the backbone, which is updated only during warm-up, adapter learning continues throughout the entire data stream. Specifically, at time $t$,} if $u_t$ has no valid group assignment, the model combines the shared backbone with $u_t$'s personal adapter $\tau_{u_t}$ for prediction, and only $\tau_{u_t}$ is updated by
\begin{equation}
\Theta_t^{\tau_{u_t}}
={}\Theta_{t-1}^{\tau_{u_t}}
-\eta\nabla_{\Theta_{t-1}^{\tau_{u_t}}}\mathcal L_t.
\label{eq:personal-adapter-update}
\end{equation}

If $u_t$ is assigned to group $g$, the loss is computed with the group adapter $\gamma_g$. The corresponding adapter update direction is
\begin{equation}
\Delta\Theta_t^{\gamma_g}
=-\eta\nabla_{\Theta_{t-1}^{\gamma_g}}\mathcal L_t,
\qquad u_t\in g.
\label{eq:group-adapter-update}
\end{equation}
The next section details the construction of group adapters.

\subsection{Gradient-Based Grouping}
\label{sec:gradient-grouping}

Task-grouping and clustered federated learning methods show that sharing updates within groups of similar tasks or clients can improve joint learning~\cite{fifty2021,gao2024,ghosh2020,guo2025,sattler2021}. However, raw behavioral features fail to provide a reliable grouping signal for personalized mental-health monitoring. The same behavior may indicate different mental-health states for different users. Section~\ref{sec:user-relation-analysis} combines behavioral features and ground-truth labels to analyze user relations and confirms that similar users exist, but this label-based similarity cannot guide online grouping, as ground-truth labels are inaccessible during prediction.
To overcome this limitation, we propose \textbf{gradient-based grouping}, where gradients describe how the model needs to change for each user. \textcolor{blue}{Prior studies have used gradient-based affinity to identify tasks or clients that can benefit from learning together~\cite{fifty2021,li2024,sattler2021}.} Following this idea, we use each user's gradients as the grouping signal instead of relying on raw behavioral similarity. The process can be divided into two steps including gradient-based user representation and grouping.

\textbf{Gradient-based User Representation.}
To represent the current user $u$\footnote{For better readability, the time subscript $t$ of $u_t$ is omitted below.}, we first compute the gradient of the loss in Eq.~\eqref{eq:classification-loss} with respect to the shared backbone parameters,
\begin{equation}
\mathbf g_t^u=\nabla_{\Theta_{t-1}^{b}}\mathcal L_t.
\label{eq:combined-gradient}
\end{equation}
Based on this gradient, we obtain the gradient history $\mathbf m_t^u$ of user $u$ using an exponential moving average,
\begin{equation}
\mathbf m_t^u=(1-\alpha)\mathbf m_{t-1}^u+\alpha\mathbf g_t^u,
\label{eq:user-gradient-history}
\end{equation}
where $\alpha$ controls the weight of the current gradient and $\mathbf m_0^u=\mathbf g_0^u$.

After that, we use principal component analysis (PCA) to reduce the dimensionality and obtain the final user representations,
\begin{equation}
\mathbf z_t^u=\operatorname{PCA}(\widetilde{\mathbf m}_t^u),
\label{eq:gradient-user-representation}
\end{equation}
where $\mathbf z_t^u\in\mathbb R^{d_s}$ is the gradient-based representation of user $u$ at time $t$, and $\widetilde{\mathbf m}_t^u$ is the standardized $\mathbf m_t^u$. This prevents coordinates with larger numerical scales from dominating PCA.

\textbf{Grouping.}
At time $t$, let $\mathcal F_t$ denote all users observed in the data stream by time $t$. Each user in $\mathcal F_t$ has accumulated at least one gradient, forming a gradient-based representation for grouping. Based on these representations, user groups $\mathcal{G}_t$ can be constructed as follows. First, every user $u\in\mathcal F_t$ is treated as a single-user group, giving $\mathcal G_t=\{\{u\}\mid u\in\mathcal F_t\}$, and the representation of the initial group $\{u\}$ is $\mathbf z_t^u$.

Then, the similarity between every pair of current groups $g_i,g_j\in\mathcal G_t$ is calculated as
\begin{equation}
S_t(g_i,g_j)=\operatorname{cos}(\mathbf z_t^{g_i},\mathbf z_t^{g_j}),
\label{eq:merge-score}
\end{equation}
where $\operatorname{cos}(\cdot,\cdot)$ denotes cosine similarity. For two initial single-user groups, Eq.~\eqref{eq:merge-score} directly compares their user representations.

The two groups with the largest nonnegative similarity are selected and merged into $g=g_i\cup g_j$. The representation of the merged group is updated as
\begin{equation}
\mathbf z_t^g=
\frac{\sum_{u\in g}\mathbf z_t^u}
{\left\|\sum_{u\in g}\mathbf z_t^u\right\|+\varepsilon},
\label{eq:group-representation}
\end{equation}
where the normalization operation makes the group representation focus on the update direction and avoid the potential noise from the gradient magnitude, enabling $\mathbf z_t^g$ summarizing the update directions of all users in the new group $g$. After each merge, the new group representation is obtained using Eq.~\eqref{eq:group-representation}, and its similarities with the remaining groups are recalculated using Eq.~\eqref{eq:merge-score}. These updated similarities determine the next two groups to merge.

Grouping process is repeated until $\kappa$ groups remain or the largest available similarity becomes negative. Once merging stops, the remaining groups form $\mathcal G_t$. For each $g\in\mathcal G_t$, its group adapter is constructed through a simple merging mechanism:
\begin{equation}
\Theta_t^{\gamma_g}
=\frac{1}{|g|}\sum_{u\in g}\Theta_t^{\tau_u}.
\label{eq:group-adapter-construction}
\end{equation}
where $\Theta_t^{\tau_u}$ denotes the current adapter parameters of user $u$, and $|g|$ is the number of users in $g$. The adapter-routing function then sets $\pi(u,\mathcal G_t)=\gamma_g$. Users that are not assigned to any group continue using their personal adapters (\ie $\tau_u$) for prediction.

\subsection{Dynamic User Reassignment}
\label{sec:dynamic-reassignment}
Although gradient-based grouping strategy leverages user gradients to provide accurate grouping results, such a static assignment may become outdated given the streaming characteristic of user behavioral data, \ie users' data arrive asynchronously, and their mental-health states may change over time. To prevent this, we propose \textbf{dynamic user reassignment} mechanism to periodically reassigns users to more suitable groups. For a user $u$ currently assigned to group $g$, let $\mathcal B^u$ denote the buffer containing the most recent behavioral data samples from $u$ observed by time $t$. The method evaluates how well each current group adapter fits these buffered data. Let $\mathcal V_t^u(g')$ denote the mean loss produced by $\gamma_{g'}$ on $\mathcal B^u$, where a lower loss indicates a better fit. Reassignment proceeds in three steps. First, once user $u$ has provided enough behavioral data, the candidate group is
\begingroup
\setlength{\abovedisplayskip}{4pt}
\setlength{\belowdisplayskip}{4pt}
\setlength{\abovedisplayshortskip}{3pt}
\setlength{\belowdisplayshortskip}{3pt}
\begin{equation}
\tilde g(u)
\ =\arg\min_{g'\in\mathcal G_t}\mathcal V_t^u(g'),
\qquad n_t^u\ge\lambda_{\mathrm m}.
\label{eq:reassignment-candidate}
\end{equation}
where $n_t^u$ is the cumulative number of behavioral data samples received from user $u$ up to time $t$. This count determines when reassignment can begin, whereas $\mathcal V_t^u(g')$ is computed only from the recent-data buffer $\mathcal B^u$. The threshold $\lambda_{\mathrm m}$ is the minimum cumulative count required before computing a candidate group. The candidate $\tilde g(u)$ is the group whose adapter gives the lowest recent loss.
Next, its improvement over the current group is
\begin{equation}
\Delta_t^{\mathrm{move}}(u)
 =\mathcal V_t^u(g)-\mathcal V_t^u(\tilde g(u)).
\label{eq:reassignment-improvement}
\end{equation}
where $\Delta_t^{\mathrm{move}}(u)$ is the loss reduction achieved by $\tilde g(u)$ relative to the current group $g$.
Finally, the resulting assignment is
\begin{equation}
g^{+}(u)
\ =
\begin{cases}
\tilde g(u), & \tilde g(u)\ne g
\ \text{and}\
\Delta_t^{\mathrm{move}}(u)\ge\delta_{\mathrm{move}},\\
g, & \text{otherwise}.
\end{cases}
\label{eq:user-reassignment}
\end{equation}
where $\delta_{\mathrm{move}}$ is the minimum loss reduction required to accept $\tilde g(u)$, preventing moves caused by small loss fluctuations.
\endgroup

\section{Experiments}
\label{sec:experiments}

We conduct extensive experiments to answer the following research questions (RQs).
\begin{itemize}[leftmargin=*,nosep]
    \item \textbf{RQ1:} How does \method\ perform compared with existing state-of-the-art (SOTA) methods?
    \item \textbf{RQ2:} How does \method\ perform when only limited personal evidence is available?
    \item \textbf{RQ3:} How do different components affect \method\ 's performance?
    \item \textbf{RQ4:} How do hyperparameters affect \method\ 's performance?
\end{itemize}

\subsection{Experimental Setup}
\label{sec:experimental-setup}

\begin{table}[!t]
\captionsetup{skip=1pt}
\caption{Statistical information of datasets.}
\label{tab:dataset-statistics}
\centering
{%
\small
\setlength{\tabcolsep}{2.2pt}
\begin{tabular*}{\linewidth}{@{\extracolsep{\fill}}cccccc@{}}
\toprule
\multirow{2}{*}{\textbf{Dataset}} & \multirow{2}{*}{\textbf{Duration}} &
\multirow{2}{*}{\textbf{\#Users}} & \multirow{2}{*}{\textbf{\#Records}} &
\textbf{Avg. User} & \textbf{Positive} \\
& & & & \textbf{Records} & \textbf{Labels (\%)} \\
\midrule
CES~\cite{nepal2024} & 2017--2022 & 218 & 35,289 & 161.9 & 28.5 \\
GLOBEM~\cite{xu2022globem} & 2018--2021 & 704 & 8,225 & 11.7 & 46.2 \\
\bottomrule
\end{tabular*}
}
\end{table}

\textbf{Dataset.}
We conduct experiments on the CES and GLOBEM datasets introduced in Section~\ref{sec:dataset-characteristics}. For CES, we convert the PHQ-4 ranges reported in prior work~\cite{chowdhury2025} into a binary target: scores from 0 to 3 are labeled $y=0$, and scores from 4 to 12 are labeled $y=1$. For GLOBEM, the provided binary depression label is used, assigning $y=0$ to PHQ-4 scores from 0 to 2 and $y=1$ to scores greater than 2. In both datasets, $y=1$ is the positive class, indicating that the user is in a mental-health-risk state, while $y=0$ denotes the negative class. Table~\ref{tab:dataset-statistics} summarizes both datasets, and Appendix~\ref{app:preprocessing} describes their preprocessing.

\textbf{Evaluation Metrics.}
Following prior studies~\cite{kadirvelu2026,timmons2025,corponi2024}, we use F1, Accuracy, Recall, and AUC to evaluate the model's ability to identify positive cases (\ie users in a mental-health-risk state)\textcolor{blue}{\ because missed positive cases can delay timely support, leading to severe mental-health consequences.} Given the label imbalance shown in Table~\ref{tab:dataset-statistics}, F1 is the primary metric. To evaluate users with limited personal evidence, we also report F1@$K$ and Recall at $K$ (R@$K$) over each user's first $K$ records. Let $\mathcal U_K$ be the set of users with at least $K$ records, and let $\mathcal E_K^u=\{(y_{u,j},\hat y_{u,j})\mid 1\le j\le K\}$ contain the labels and prequential predictions for the first $K$ records of user $u$. F1 is calculated from each eligible user's first $K$ predictions and then averaged across users.
\begin{equation}
\mathrm{F1}@K
=\frac{1}{|\mathcal U_K|}
\sum_{u\in\mathcal U_K}
\mathrm{F1}(\mathcal E_K^u).
\label{eq:f1-at-k}
\end{equation}
where $\mathrm{F1}(\mathcal E_K^u)$ is user $u$'s F1 for the mental-health-risk class. R@$K$ is calculated in the same way by replacing F1 with Recall.

\textbf{Baseline.}
We choose two types of baselines. The \textbf{offline learning-based} methods include conventional machine learning (ML) models: XGBoost (XGB)~\cite{chen2016xgboost}, support vector machine (SVM)~\cite{cortes1995svm}, logistic regression (LR)~\cite{cox1958logistic}, random forest (RF)~\cite{breiman2001random}, LightGBM (LGBM)~\cite{ke2017lightgbm}, and decision tree (DT)~\cite{quinlan1986decision}; and deep learning (DL) models: long short-term memory with attention (LSTM)~\cite{hochreiter1997lstm,luong2015attention}, Transformer (Trans.)~\cite{vaswani2017attention}, temporal convolutional network (TCN)~\cite{bai2018tcn}, and multilayer perceptron (MLP)~\cite{rumelhart1986backprop}. The \textbf{online learning-based} methods include HBP~\cite{sahoo2018odl}, KOIL~\cite{hu2015koil}, I$^2$DS~\cite{you2023oli2ds}, and IFL~\cite{you2024olifl}.

\textbf{Experimental Setting.}
The data triplets from all users are combined into a single stream and ordered by collection time. At time $t$, each online method processes $(x_t,u_t,y_t)$ by first predicting $\hat y_t$ from $(x_t,u_t)$ with the parameters learned through time $t-1$, then computing the loss against $y_t$ and using its gradients to update the parameters. Each online baseline is evaluated under two settings. In the \textbf{global setting}, all users share one model, and every incoming data triplet updates that model. In the \textbf{per-user setting}, each user maintains an independent model that is updated only by that user's data triplets. \textcolor{blue}{We tune the hyperparameters of each online method using the initial $T_{\mathrm{warm\text{-}up}}$ data triplets. For offline methods, each dataset is chronologically split into training, validation, and test subsets in a $7{:}1{:}2$ ratio. We select offline hyperparameters on the validation set. Performance is reported on the test dataset as the mean over five random seeds.}

\textbf{Implementation Details.}
\method{} uses a Transformer backbone~\cite{vaswani2017attention} and rank-4 LoRA adapters~\cite{hu2022lora}. In Eq.~\eqref{eq:combined-gradient}, we take the gradient of the task loss with respect to the residual projection weights at the output of the Transformer backbone. We cap the PCA output dimension $d_s$ in Eq.~\eqref{eq:gradient-user-representation} at 8. On both datasets, we set $\gamma=2$ for the focal loss and keep the adapters trainable throughout the stream. After warm-up, initial grouping requires five records per user. If fewer than ten users qualify, we lower the threshold to one record and proceed if at least two users qualify. At initial grouping and every 10 group updates thereafter, we consider users with at least $\lambda_{\mathrm m}$ triplets for reassignment. A move requires a reduction of at least $\delta_{\mathrm{move}}$ in mean loss over the user's latest 64 triplets or all available triplets if fewer.
On CES, we train the backbone with AdamW~\cite{loshchilov2019adamw} at a learning rate of $2\times10^{-4}$ and the adapters with Adam~\cite{kingma2015adam} at $7\times10^{-3}$. After 300 warm-up triplets, we update groups every 100 triplets for users with at least 10 records. We set the gradient weight $\alpha=0.20$, minimum group count $\kappa=5$, reassignment threshold $\lambda_{\mathrm m}=20$, and loss margin $\delta_{\mathrm{move}}=0.01$.
On GLOBEM, we train the backbone with AdamW at a learning rate of $3\times10^{-4}$ and the adapters with Adam at $5\times10^{-3}$. After 120 warm-up triplets, we update groups every 120 triplets for users with at least two records. We set $\alpha=0.10$, $\kappa=5$, $\lambda_{\mathrm m}=20$, and $\delta_{\mathrm{move}}=0.01$. \textcolor{blue}{Appendix~\ref{app:baseline-settings} describes the baseline methods.}

\subsection{Main Results (RQ1)}

\begin{table*}[t]
\centering
\caption{Overall performance on CES and GLOBEM, where bold and underlined values indicate the best and second-best means, respectively.}
\label{tab:main}
\scriptsize
\setlength{\tabcolsep}{1.05pt}
\renewcommand{\arraystretch}{0.92}
\definecolor{f1row}{HTML}{C9E8FF}
\resizebox{\textwidth}{!}{%
\begin{tabular}{@{}l|l|*{6}{c}|*{4}{c}|*{4}{c}|*{4}{c}|c@{}}
\toprule
\multirow{2}{*}{\textbf{Dataset}} &
\multirow{2}{*}{\textbf{Metric}} &
\multicolumn{6}{c|}{\textbf{Offline ML}} &
\multicolumn{4}{c|}{\textbf{Offline DL}} &
\multicolumn{4}{c|}{\textbf{Online (Global)}} &
\multicolumn{4}{c|}{\textbf{Online (Per-user)}} &
\textbf{Ours} \\
\cmidrule(lr){3-8}\cmidrule(lr){9-12}\cmidrule(lr){13-16}\cmidrule(lr){17-20}\cmidrule(lr){21-21}
& & XGB & SVM & LR & RF & LGBM & DT
& LSTM & Trans. & TCN & MLP
& HBP & KOIL & I$^2$DS & IFL
& HBP & KOIL & I$^2$DS & IFL
& \method \\
\midrule
\multirow{4}{*}{CES}
& Recall & 0.442 & 0.456 & 0.460 & 0.439 & 0.418 & 0.450
& 0.426 & 0.293 & 0.379 & 0.336
& 0.864 & \textbf{0.939} & 0.876 & \underline{0.894}
& 0.505 & 0.482 & 0.740 & 0.677
& 0.757 \\
& Accuracy & 0.713 & 0.668 & 0.612 & 0.722 & 0.723 & 0.632
& 0.546 & 0.612 & 0.582 & 0.603
& 0.421 & 0.338 & 0.410 & 0.383
& 0.724 & 0.753 & 0.721 & \underline{0.789}
& \textbf{0.821} \\
& AUC & 0.713 & 0.661 & 0.610 & 0.736 & 0.721 & 0.622
& 0.519 & 0.535 & 0.550 & 0.546
& 0.586 & 0.541 & 0.605 & 0.582
& 0.743 & 0.727 & 0.802 & \underline{0.861}
& \textbf{0.875} \\
\rowcolor{f1row}
\cellcolor{white} & F1 & 0.480 & 0.451 & 0.416 & 0.486 & 0.475 & 0.423
& 0.338 & 0.285 & 0.337 & 0.329
& 0.459 & 0.447 & 0.458 & 0.452
& 0.511 & 0.527 & 0.601 & \underline{0.647}
& \textbf{0.707} \\
\midrule
\multirow{4}{*}{GLOBEM}
& Recall & 0.499 & 0.531 & 0.575 & 0.450 & 0.528 & 0.427
& 0.155 & 0.448 & 0.318 & 0.404
& \underline{0.976} & \textbf{0.983} & 0.967 & 0.969
& 0.550 & 0.503 & 0.717 & 0.691
& 0.850 \\
& Accuracy & 0.578 & 0.561 & 0.540 & 0.571 & 0.572 & 0.548
& 0.513 & 0.499 & 0.521 & 0.525
& 0.471 & 0.464 & 0.474 & 0.471
& 0.544 & 0.689 & \underline{0.730} & \textbf{0.732}
& 0.710 \\
& AUC & 0.625 & 0.560 & 0.555 & 0.622 & 0.622 & 0.559
& 0.505 & 0.503 & 0.517 & 0.527
& 0.507 & 0.494 & 0.529 & 0.520
& 0.566 & 0.630 & 0.788 & \textbf{0.798}
& \underline{0.788} \\
\rowcolor{f1row}
\cellcolor{white} & F1 & 0.524 & 0.538 & 0.545 & 0.502 & 0.539 & 0.477
& 0.236 & 0.414 & 0.384 & 0.439
& 0.630 & 0.629 & 0.629 & 0.628
& 0.527 & 0.600 & \underline{0.710} & 0.704
& \textbf{0.730} \\
\bottomrule
\end{tabular}%
}
\end{table*}

Table~\ref{tab:main} reports the overall performance comparison of \method\ against the baselines. Based on it, we have the following findings.

\begin{figure}[!t]
\centering
\includegraphics[width=\linewidth,trim=0 2pt 0 0,clip]{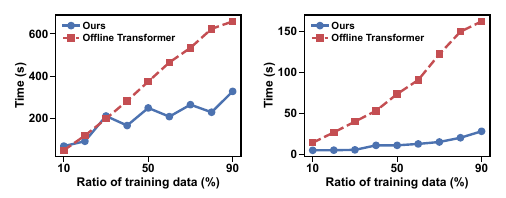}
\captionsetup{skip=1pt}
\caption{Training efficiency comparison of OCAP and an offline learning-based method. \emph{Left}: CES. \emph{Right}: GLOBEM.}
\Description{Two line charts compare Offline Transformer retraining with online updates over each newly arrived interval on CES and GLOBEM.}
\label{fig:efficiency}
\end{figure}

\textbf{First, online learning improves both predictive performance and adaptation efficiency for continuously arriving mental-health data.}
On CES, the global online baselines are competitive with the offline models in F1, while the per-user online baselines outperform the best offline model. On GLOBEM, the online baselines outperform the best offline model even in the global setting. For example, global HBP achieves an F1 of 0.6307, a 15.7\% improvement over logistic regression, the strongest offline baseline. This advantage matters for continuous mental-health monitoring because each new assessment can inform how the model interprets subsequent changes in a user's sensing data. Furthermore, we conduct an \textbf{efficiency analysis} to examine whether online adaptation also reduces the cost of processing a growing stream. Figure~\ref{fig:efficiency} shows that offline retraining becomes increasingly expensive because it repeatedly processes all accumulated data, whereas \method\ updates only from each newly arrived 10\% interval. At 90\% stream progress, offline retraining requires 100.6\% and 470.2\% more time than online adaptation on CES and GLOBEM, respectively. The improvements in both predictive performance and adaptation efficiency demonstrate that online learning is essential for timely mental-health monitoring over continuously arriving data.

\textbf{Second, user-level personalization is necessary to capture heterogeneous behavior--state relationships and avoid biased common predictions.}
Across the two datasets, online baselines generally achieve higher F1 in the per-user setting than in the global setting. For example, on CES, per-user IFL makes fewer false alarms than global IFL, and its F1 rises from 0.4526 to 0.6473, a relative gain of 43.0\%. One possible reason for the lower false-alarm rate is that a per-user model learns which behaviors have signaled risk for that individual. Without personalization, the global online methods tend to predict most users as being at mental-health risk, yielding high Recall but low F1 and Accuracy.

\textbf{Third, grouping users with similar update needs further strengthens personalization by supplementing individual evidence with information learned from those users.}
\method\ achieves the best F1 on both datasets.
On CES, it also attains the best Accuracy and AUC while maintaining strong Recall, showing consistent performance under the highly imbalanced label distribution.
On GLOBEM, its F1 remains the best and its other metrics are comparable to the strongest baselines.
These gains come from grouping users with similar update directions.
Averaging their adapters supplements limited personal evidence with relevant information, while reassignment prevents outdated sharing relationships from suppressing personalization.
The next section examines low-evidence performance.

\subsection{Low-Evidence Performance (RQ2)}
\label{sec:low-evidence}
\begin{table}[t]
\centering
\captionsetup{skip=3pt}
\caption{Low-evidence performance, where Impro.\ denotes the improvement over the best baseline.}
\label{tab:cold-start}
{%
    \scriptsize
    \setlength{\tabcolsep}{2.0pt}
    \renewcommand{\arraystretch}{1.05}
    \resizebox{\linewidth}{!}{%
    \begin{tabular}{@{}lcccc@{\hspace{6pt}}cccc@{}}
    \toprule
    \multirow{2}{*}{\textbf{Method}} &
    \multicolumn{4}{c}{\textbf{CES}} &
    \multicolumn{4}{c}{\textbf{GLOBEM}} \\
    \cmidrule(lr){2-5}\cmidrule(lr){6-9}
    & F1@5 & F1@10 & R@5 & R@10
    & F1@5 & F1@10 & R@5 & R@10 \\
    \midrule
    HBP
    & 0.155 & 0.158 & 0.221 & 0.250
    & 0.276 & 0.309 & 0.350 & 0.398 \\
    KOIL
    & 0.205 & 0.186 & 0.227 & 0.201
    & 0.348 & 0.303 & 0.362 & 0.293 \\
    I$^2$DS
    & 0.232 & \underline{0.242} & 0.288 & \underline{0.301}
    & \underline{0.406} & \underline{0.458} & \underline{0.433} & \underline{0.476} \\
    IFL
    & \underline{0.232} & 0.226 & \underline{0.293} & 0.295
    & 0.391 & 0.422 & 0.424 & 0.442 \\
    \midrule
    \textbf{\method}
    & \textbf{0.268} & \textbf{0.256} & \textbf{0.373} & \textbf{0.375}
    & \textbf{0.434} & \textbf{0.463} & \textbf{0.513} & \textbf{0.538} \\
    Impro.
    & +15.4\% & +5.5\% & +27.6\% & +24.6\%
    & +7.0\% & +1.1\% & +18.5\% & +12.9\% \\
    \bottomrule
    \end{tabular}%
    }
}
\end{table}

Table~\ref{tab:cold-start} reports performance over each user's first $K$ records. \textbf{Overall, \method\ outperforms all baselines in every evaluated case.} For example, on CES, \method{} improves F1@5 by 15.4\% over IFL and F1@10 by 5.5\% over I$^2$DS. When predicting a user's fifth assessment, each per-user baseline has seen only the four preceding assessments from that user. IFL uses the observed feature values to estimate how informative each sensing feature is. I$^2$DS uses the observed class frequencies to weight misclassification errors. If all four labels indicate low risk, neither model has a personal example linking that user's sensing data to a high-risk assessment. In \method{}, the shared backbone learns associations between behavior and risk across users during warm-up. A new user's personal adapter can build on those associations before the user qualifies for grouping. Once the user joins a group, observations from users with similar gradient directions also contribute to the adapter used for subsequent predictions. This mechanism improves predictions under limited personal evidence while limiting interference from users with dissimilar update needs.

\subsection{Ablation Study (RQ3)}

\begin{figure}[!t]
\centering
\includegraphics[width=\linewidth,trim=0 1pt 0 0,clip]{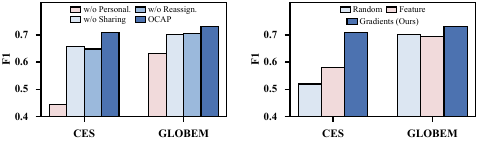}
\caption{Performance comparison of OCAP and its variants. \emph{Left}: Component ablation. \emph{Right}: Grouping-signal ablation.}
\Description{Two side-by-side grouped bar charts compare component variants and grouping-signal variants within each dataset.}
\label{fig:ablation-results}
\end{figure}

To evaluate the contribution of each component in \method{}, we first construct three variants.
\textbf{w/o Personalization} removes the user adapters and makes predictions with the shared backbone alone.
\textbf{w/o Sharing} disables user grouping while retaining an independent adapter for each user.
\textbf{w/o Reassignment} retains each user's initial group assignment for all later data pairs.
Then, in Section~\ref{sec:gradient-grouping}, we propose gradient-based grouping to identify users with similar update directions.
To evaluate this grouping signal, we construct two additional variants while keeping the remaining components unchanged.
\textcolor{blue}{\textbf{Random} assigns users to groups randomly, whereas \textbf{Feature} groups users using cosine similarity computed directly from their raw behavioral data.}
The results are shown in Figure~\ref{fig:ablation-results}.

\textbf{Effect of Components.}
The left panel of Figure~\ref{fig:ablation-results} shows that \method\ consistently performs best on both datasets.
Removing personalization causes the largest degradation, especially on CES, confirming that a shared backbone alone cannot capture heterogeneous user patterns.
Removing group sharing also reduces F1 because each personal adapter then learns only from its user's limited data.
Performance further declines without user reassignment, showing that fixed groups become less suitable as newly arriving data change users' update directions.
These degradations show that the three components provide complementary benefits.

\textbf{Effect of the Grouping Signal.}
The right panel of Figure~\ref{fig:ablation-results} shows that random and feature-based grouping vary across the two datasets, and feature-based grouping is even weaker than random assignment on GLOBEM.
This instability indicates that similar observed behaviors do not consistently imply similar mental-health prediction patterns.
In contrast, gradient-based grouping achieves the highest F1 on both datasets because update directions directly describe how each user's adapter needs to learn.
Therefore, they reliably identify users that can share.

\subsection{Hyperparameter Sensitivity Analysis (RQ4)}

\begin{figure}[!t]
\setlength{\abovecaptionskip}{4pt}
\centering
\includegraphics[width=\columnwidth]{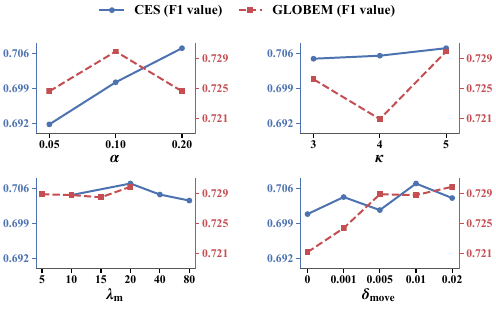}
\caption{Sensitivity analysis of OCAP under varying hyperparameter settings on both CES and GLOBEM datasets.}
\Description{Four line charts show F1 against each hyperparameter. Blue circles use the left axis for CES, and red squares use the right axis for GLOBEM.}
\label{fig:hyperparameter-sensitivity}
\end{figure}

Figure~\ref{fig:hyperparameter-sensitivity} shows that $\alpha$ and $\delta_{\mathrm{move}}$ are the more sensitive hyperparameters, $\lambda_{\mathrm m}$ is stable on both datasets, and the sensitivity to $\kappa$ depends on the dataset.
For $\alpha$, CES improves as more weight is placed on the current update direction, whereas GLOBEM peaks at an intermediate value.
CES has much longer user histories than GLOBEM, so its update directions are better supported and a larger $\alpha$ can follow recent changes; the sparser GLOBEM histories require stronger smoothing to reduce the effect of noisy updates.
The movement margin $\delta_{\mathrm{move}}$ also has a visible effect because a small value accepts marginal and potentially unstable reassignments, while an overly large value can block useful changes.
Performance becomes stable on GLOBEM once a moderate margin is applied and peaks at $0.01$ on CES.
In contrast, changing $\lambda_{\mathrm m}$ produces only minor variation, indicating that reassignment is not sensitive to the exact evidence threshold once a basic amount of user history is available.
Finally, $\kappa$ has little effect on CES but causes larger fluctuations on GLOBEM because sparse user histories make its group construction more sensitive to the selected number of groups.
\FloatBarrier

\section{Conclusion}
\label{sec:conclusion}

This paper explores the potential of leveraging online learning to improve personalized mental-health monitoring.
Our analysis reveals that fixed offline models cannot adapt promptly to evolving associations between sensed user behaviors and mental-health states. Meanwhile, applying online learning is constrained by the slow accumulation of personal data.
Sharing information across users can supplement this limited evidence, but differences in users' behavior-state relationships and their evolution over time make fixed sharing relationships unreliable.
These challenges motivate our central idea: learning personal models continually, sharing information only among users with truly similar learning needs, and revising these relationships as new evidence arrives. Following this idea, \method\ utilizes a shared backbone to capture common behavioral trends, paired with continually updated personal adapters to capture user-specific patterns. To overcome the lack of individual data, our method uses gradient directions to identify users who share identical learning needs. By grouping these similar users and merging their adapters, individuals with limited data can collaboratively borrow knowledge from similar users. Furthermore, \method\ periodically evaluates recent data and dynamically reassigns users to more suitable groups. Extensive experiments on real-world datasets validate the effectiveness of our \method.

\section{Limitations and Ethical Considerations}
\label{sec:ethics}

\textbf{Limitations.}
First, CES and GLOBEM both track college students and rely on self-reported symptoms~\cite{nepal2024,xu2022globem}. Whether \method{} generalizes to other populations and sensing setups remains unclear. Future work could evaluate \method{} in community cohorts that use different devices and assessment schedules.
Second, users may miss assessments or respond at irregular intervals, leaving fewer recent labels for adapter updates and reassignment. Future work could use observed survey response times and missed assessments to evaluate adaptation under irregular feedback.
Third, \method{} groups users with similar gradient histories, but the projected gradients do not directly identify which behaviors account for that similarity. Future work could use large language models to propose behavioral explanations for each group and ask domain experts to validate them against the underlying sensing records.

\textbf{Ethical considerations.}
This study uses the de-identified CES and GLOBEM datasets, whose original collection protocols received institutional ethical approval and obtained participant consent~\cite{nepal2024,xu2022globem}.
Passive-sensing data and learned user representations may reveal sensitive behavior, so future use requires informed consent, data minimization, secure access, and privacy auditing.
Differences in population coverage, device access, missing data, and feedback frequency may also bias predictions and adapter sharing, so deployment should evaluate subgroup false-positive and false-negative rates.
\method\ is a decision-support tool and should not be used for automatic diagnosis, punitive decisions, employment or insurance screening, or covert surveillance.
Errors may delay support or trigger unnecessary intervention, so human oversight is essential throughout deployment.

\section{Generative AI Usage}

Generative AI tools assisted with language editing, code refinement, and figure presentation throughout the research process.
The authors reviewed and verified every suggestion and remain fully responsible for this work.

\begin{acks}
This work is supported by the Singapore Ministry of Education's Academic Research Fund (AcRF) Tier 1 grant, the SUTD Kickstarter Initiative (SKI~2021\_06\_12), the SMU-SUTD Internal Research Grant Call (SMU-SUTD~2023\_02\_01), and the National Natural Science Foundation of China (U2468203 and 62402380).
\end{acks}

\bibliographystyle{ACM-Reference-Format}
\addtolength{\bibsep}{0pt plus 1pt}
\bibliography{references}

\appendix
\section{Dataset Preprocessing}
\label{app:preprocessing}

The details of data preprocessing are as follows. \textbf{(1) Feature extraction.} CES uses the 35 behavioral features adopted by I-HOPE~\cite{chowdhury2025}, plus a device-platform indicator. GLOBEM uses released features from seven phone and wearable modalities, selecting the 128 highest-variance behavioral features plus two platform indicators. \textbf{(2) Aggregation.} CES matches each daily feature row to a PHQ-4 assessment by user and day. GLOBEM anchors each record to a weekly depression survey and joins the released modality features on participant and survey date. \textbf{(3) Missing values.} CES fills missing features with zero. GLOBEM removes nonnumeric features and features with over 90\% missingness, then imputes the remaining missing values with feature medians. \textbf{(4) Normalization.} CES applies per-user population z-scores to these 36 features, while retaining the numeric day as an unscaled 37th input, and GLOBEM applies population z-scores feature-wise.

\section{Baselines}
\label{app:baseline-settings}

Here, we summarize the baselines compared with our \method{}. The selected baselines can be categorized as \textbf{offline methods} which includes conventional machine learning and deep learning models, and \textbf{online methods} which update with each new assessment, either across all users (\ie{}global setting) or separately for each user (\ie{}per-user setting).

\noindent\textbf{Offline machine learning methods:}
\begin{itemize}[leftmargin=*,nosep]
    \item \textbf{XGBoost (XGB)}~\cite{chen2016xgboost} adds trees in sequence to correct earlier errors and penalizes tree complexity.
    \item \textbf{Support vector machine (SVM)}~\cite{cortes1995svm} uses a polynomial kernel to learn a nonlinear, maximum-margin boundary between risk classes.
    \item \textbf{Logistic regression (LR)}~\cite{cox1958logistic} models the log odds of a high-risk assessment as a linear function of the sensing features.
    \item \textbf{Random forest (RF)}~\cite{breiman2001random} averages predictions from trees trained on bootstrap samples with random feature subsets at each split.
    \item \textbf{LightGBM (LGBM)}~\cite{ke2017lightgbm} uses leaf-wise gradient boosting, expanding the leaf that offers the largest reduction in training loss.
    \item \textbf{Decision tree (DT)}~\cite{quinlan1986decision} tests a feature threshold at each split and estimates risk from the class distribution at the resulting leaf.
\end{itemize}

\noindent\textbf{Offline deep learning methods:}
\begin{itemize}[leftmargin=*,nosep]
    \item \textbf{LSTM}~\cite{hochreiter1997lstm,luong2015attention} encodes observations in recurrent hidden states and uses attention to combine these states for risk prediction.
    \item \textbf{Transformer}~\cite{vaswani2017attention} uses self-attention to learn dependencies between observations throughout a sensing history.
    \item \textbf{Temporal convolutional network (TCN)}~\cite{bai2018tcn} stacks temporal convolutions to learn patterns at multiple time scales.
    \item \textbf{Multilayer perceptron (MLP)}~\cite{rumelhart1986backprop} learns nonlinear interactions among sensing features through fully connected layers.
\end{itemize}

\noindent\textbf{Online learning methods:}
\begin{itemize}[leftmargin=*,nosep]
    \item \textbf{HBP}~\cite{sahoo2018odl} adapts network depth online by combining layer predictions and giving more weight to layers with lower losses.
    \item \textbf{KOIL}~\cite{hu2015koil} optimizes AUC by ranking positive records against negative ones using a fixed support-vector buffer per class.
    \item \textbf{I$^2$DS}~\cite{you2023oli2ds} selects informative features from incomplete records and adjusts error costs as class frequencies change.
    \item \textbf{IFL}~\cite{you2024olifl} handles missing features and labels by tracking feature importance and weighting inferred labels by confidence.
\end{itemize}

\begin{table}[!t]
\centering
\caption{Performance comparison under different label delay settings.}
\label{tab:label-delay}
\small
\begin{tabular}{@{}ccccc@{}}
\toprule
& \multicolumn{2}{c}{\textbf{CES}} & \multicolumn{2}{c}{\textbf{GLOBEM}} \\
\cmidrule(lr){2-3}\cmidrule(l){4-5}
\textbf{Delay (days)} & IFL & \method & I$^2$DS & \method \\
\midrule
0  & 0.6538 & \textbf{0.7060} & 0.7293 & \textbf{0.7359} \\
5  & 0.6302 & \textbf{0.6842} & 0.7028 & \textbf{0.7058} \\
7  & 0.6162 & \textbf{0.6823} & 0.7014 & \textbf{0.7070} \\
14 & 0.5897 & \textbf{0.6484} & 0.6500 & \textbf{0.6742} \\
\bottomrule
\end{tabular}
\end{table}

\begin{table}[!t]
\centering
\caption{Performance comparison under different input-level differential privacies.}
\label{tab:input-privacy}
\small
\begin{tabular}{@{}lcccc@{}}
\toprule
& \multicolumn{2}{c}{\textbf{CES}} & \multicolumn{2}{c}{\textbf{GLOBEM}} \\
\cmidrule(lr){2-3}\cmidrule(l){4-5}
\textbf{Setting} & IFL & \method & I$^2$DS & \method \\
\midrule
Original      & 0.6538 & \textbf{0.7060} & 0.7293 & \textbf{0.7359} \\
Clipping only & 0.6191 & \textbf{0.7040} & 0.6319 & \textbf{0.7315} \\
$\epsilon=4$  & 0.3716 & \textbf{0.6342} & 0.4780 & \textbf{0.6895} \\
$\epsilon=8$  & 0.3847 & \textbf{0.6967} & 0.4793 & \textbf{0.7286} \\
\bottomrule
\end{tabular}
\end{table}

\section{Robustness Analysis}
\label{app:robustness}

\subsection{Effects of Label Delay}
\label{app:label-delay}

In practice, phones and wearables can record changes in behavior days before a user completes a symptom assessment for mental-health monitoring. Until the assessment arrives, the model continues to predict risk using feedback from earlier assessments. This may result in the label delay issue.
To explore how delayed feedback affects the performance of \method{}. On each dataset, we compare \method{} with the strongest online baseline, namely per-user IFL on CES and per-user I$^2$DS on GLOBEM. We keep the prediction dates fixed and release each assessment label after 0, 5, 7, or 14 calendar days. Table~\ref{tab:label-delay} reports the F1 scores for each delay on both datasets. \method{} consistently outperforms the strongest baseline on both datasets, even when labels arrive two weeks after prediction, demonstrating its robustness to delayed feedback.

\subsection{Effects of Differential Privacy}
\label{app:privacy}

Sensing records can reveal a user's daily routines, and assessment labels disclose whether the user reports elevated symptoms. Protecting both inputs can also obscure patterns that a model uses to predict risk. Therefore, we examine how input-level differential privacy (DP) affects the performance of \method{}.

For each dataset, we select the online baseline with the highest F1 on the original inputs, namely per-user IFL on CES and per-user I$^2$DS on GLOBEM. We clip each feature vector to an $\ell_2$ norm of at most one and add Gaussian noise~\cite{balle2018gaussian}. We protect the binary assessment label using randomized response~\cite{dwork2014foundations}. We compare privacy budgets of $\epsilon=4$ and $\epsilon=8$ per processed record, with $\delta=10^{-6}$ and $\epsilon$ divided equally between features and labels. Table~\ref{tab:input-privacy} also reports F1 on the original inputs and with clipping alone. Compared with baselines, \method{} exhibits smaller performance degradation under DP, demonstrating its robustness to privacy-preserving perturbations.

\section{Algorithms of \method}
\label{app:algorithms}

For better understanding, we summarize the three main procedures of \method\ below. Algorithm~\ref{alg:ocap} presents the overall online procedure of \method{}, from backbone warm-up and adapter updates to user grouping and reassignment. Algorithm~\ref{alg:gradient-grouping} describes how \method{} groups users with similar gradient representations and constructs an adapter for each group. Algorithm~\ref{alg:dynamic-reassignment} describes how \method{} compares group adapters on a user's recent records to decide whether to move the user to another group.

\begin{algorithm}[!t]
\caption{Overall online procedure of \method.}
\label{alg:ocap}
\begin{algorithmic}[1]
\Require Data stream $\mathcal S=\{(x_t,u_t,y_t)\}_{t=1}^{T}$; $T_{\mathrm{warm\text{-}up}}$; $\eta$, $\alpha$, $\varepsilon$, $\kappa$, $\lambda_{\mathrm m}$, and $\delta_{\mathrm{move}}$
\Ensure Online predictions $\{\hat y_t\}_{t=1}^{T}$ and final model state
\State Initialize the backbone, user adapters, an empty group set $\mathcal G_0$, and empty gradient histories
\For{$t=1,\ldots,T$}
    \State Receive $(x_t,u_t)$ and let $u\leftarrow u_t$
    \State Predict $\hat y_t$ using the state at $t-1$ and $\pi(u,\mathcal G_{t-1})$
    \State Observe $y_t$ and compute $\mathcal L_t$ using Eq.~\eqref{eq:classification-loss}
    \State Compute $\mathbf g_t^u$ via Eq.~\eqref{eq:combined-gradient}. If valid, initialize $\mathbf m_t^u$ with it or update the existing history via Eq.~\eqref{eq:user-gradient-history}
    \If{$t\le T_{\mathrm{warm\text{-}up}}$}
        \State Update the backbone using Eq.~\eqref{eq:backbone-update}
    \Else
        \State Freeze the backbone, $\Theta_t^b\leftarrow\Theta_{t-1}^b$
    \EndIf
    \State Update the routed adapter using Eq.~\eqref{eq:personal-adapter-update} or~\eqref{eq:group-adapter-update}
    \If{the current triplet completes a group-update interval}
        \State Compute PCA representations for eligible users via Eq.~\eqref{eq:gradient-user-representation}
        \State Apply \textbf{Algorithm~\ref{alg:gradient-grouping}}
        \State Apply \textbf{Algorithm~\ref{alg:dynamic-reassignment}}
    \Else
        \State $\mathcal G_t\leftarrow\mathcal G_{t-1}$
    \EndIf
\EndFor
\end{algorithmic}
\end{algorithm}

\begin{algorithm}[!ht]
\caption{Gradient-based user grouping.}
\label{alg:gradient-grouping}
\begin{algorithmic}[1]
\Require Eligible users $\mathcal F_t$; user representations $\{\mathbf z_t^u\}$; user adapters $\{\tau_u\}$; minimum group count $\kappa$
\Ensure Group set $\mathcal G_t$; group adapters $\{\gamma_g\}$; routing function $\pi$
\State $\mathcal G_t\leftarrow\{\{u\}\mid u\in\mathcal F_t\}$ and $\mathbf z_t^{\{u\}}\leftarrow\mathbf z_t^u$
\While{$|\mathcal G_t|>\kappa$}
    \State $(g_i,g_j)\leftarrow\arg\max_{g_i\ne g_j;\,g_i,g_j\in\mathcal G_t} S_t(g_i,g_j)$
    \If{$S_t(g_i,g_j)<0$}
        \State \textbf{break}
    \EndIf
    \State Merge $g_i$ and $g_j$ into $g=g_i\cup g_j$
    \State Update $\mathbf z_t^g$ and its similarities using Eqs.~\eqref{eq:group-representation} and~\eqref{eq:merge-score}
\EndWhile
\For{each $g\in\mathcal G_t$}
    \State Construct $\gamma_g$ using Eq.~\eqref{eq:group-adapter-construction}
    \State Set $\pi(u,\mathcal G_t)\leftarrow\gamma_g$ for every $u\in g$
\EndFor
\State Set $\pi(u,\mathcal G_t)\leftarrow\tau_u$ for every unassigned user $u$
\end{algorithmic}
\end{algorithm}

\begin{algorithm}[!ht]
\caption{Dynamic user reassignment.}
\label{alg:dynamic-reassignment}
\begin{algorithmic}[1]
\Require Group set $\mathcal G_t$; group adapters $\{\gamma_g\}$; recent-data buffers $\{\mathcal B^u\}$; cumulative data counts $\{n_t^u\}$; thresholds $\lambda_{\mathrm m}$ and $\delta_{\mathrm{move}}$
\Ensure Updated $\mathcal G_t$, group adapters, and routing function $\pi$
\For{each assigned user $u$}
    \State Let $g\in\mathcal G_t$ be the current group of $u$
    \If{$n_t^u\ge\lambda_{\mathrm m}$}
        \State Evaluate $\mathcal V_t^u(g')$ for every $g'\in\mathcal G_t$
        \State Compute $\tilde g(u)$, $\Delta_t^{\mathrm{move}}(u)$, and $g^{+}(u)$ using Eqs.~\eqref{eq:reassignment-candidate}--\eqref{eq:user-reassignment}
        \If{$g^{+}(u)\ne g$}
            \State Move $u$ from $g$ to $g^{+}(u)$
            \State Rebuild the affected adapters using Eq.~\eqref{eq:group-adapter-construction}
            \State Update $\pi$ for the affected users
        \EndIf
    \EndIf
\EndFor
\end{algorithmic}
\end{algorithm}

\section{In-depth Analysis}
\label{app:in-depth-analysis}

\subsection{Effects of Gradient Weighting}
\method{} uses a fixed weight $\alpha$ to update each user's gradient history. When a new gradient points away from the user's past update direction, it may signal that the model needs to adapt. We conduct experiments to explore whether giving more weight to a gradient that departs from the user's past update direction improves prediction.
We compare the fixed $\alpha$ with an adaptive weight $\alpha_t^u=0.05+0.15[1-\cos(\mathbf g_t^u,\mathbf m_{t-1}^u)]/2$. The adaptive weight ranges from 0.05 when the directions agree to 0.20 when they are opposite. As shown in Table~\ref{tab:gradient-weight}, the adaptive rule achieves F1 scores of 0.6950 on CES and 0.7279 on GLOBEM. The adaptive setting may amplify noisy gradient changes, slightly reducing performance, but remains competitive with the baselines.

\suppressfloats[t]
\begin{table}[t]
\centering
\caption{Performance comparison under fixed and adaptive gradient weighting.}
\label{tab:gradient-weight}
\small
\begin{tabular}{@{}lrr@{}}
\toprule
\textbf{$\alpha$} & \textbf{CES} & \textbf{GLOBEM} \\
\midrule
Best baseline & 0.6538 & 0.7293 \\
\midrule
Adaptive & 0.6950 & 0.7279 \\
\textbf{Fixed (Ours)} & \textbf{0.7076} & \textbf{0.7308} \\
\bottomrule
\end{tabular}
\par\medskip\nextfloat
\caption{Performance comparison under different adapter aggregation strategies.}
\label{tab:adapter-aggregation}
\small
\begin{tabular}{@{}lrr@{}}
\toprule
\textbf{Aggregation strategies} & \textbf{CES} & \textbf{GLOBEM} \\
\midrule
Best baseline & 0.6538 & 0.7293 \\
\midrule
Data count & 0.6930 & 0.7365 \\
Loss variance & 0.7012 & 0.7320 \\
Attention & 0.7031 & 0.7320 \\
\textbf{Equal (Ours)} & \textbf{0.7076} & \textbf{0.7308} \\
\bottomrule
\end{tabular}
\end{table}

\begin{table}[t]
\centering
\caption{Performance comparison under different reassignment margins.}
\label{tab:reassignment-margin}
\small
\begin{tabular}{@{}lrr@{}}
\toprule
\textbf{Margin setting} & \textbf{CES} & \textbf{GLOBEM} \\
\midrule
Best baseline & 0.6538 & 0.7293 \\
\midrule
Relative $\rho=0.01$ & 0.7029 & 0.7355 \\
Standardized $\tau=0.10$ & 0.7046 & 0.7279 \\
\textbf{Absolute 0.01 (Ours)} & \textbf{0.7076} & \textbf{0.7308} \\
\bottomrule
\end{tabular}
\end{table}

\flushbottom
\subsection{Effects of Adapter Aggregation Strategies}
\method{} gives every user adapter equal weight when constructing a group adapter. Some users have contributed many more records than others, and some adapters make more consistent predictions on recent assessments. We conduct experiments to explore how the weights assigned to individual user adapters affect the predictive performance of the group adapter.
We compare four strategies for weighting the user adapters in Eq.~\eqref{eq:group-adapter-construction}. Each strategy assigns a score $a_t^u$ to user $u$. The group adapter is $\Theta_t^{\gamma_g}=\sum_{u\in g}w_t^u\Theta_t^{\tau_u}$, where $w_t^u=a_t^u/\sum_{v\in g}a_t^v$.
\textbf{Equal} sets $a_t^u=1$, so each member contributes the same weight.
\mbox{\textbf{Data count}} sets $a_t^u=n_t^u$, the number of labeled records observed for user $u$.
\mbox{\textbf{Loss variance}} sets $a_t^u=(s_{t,u}^2+10^{-6})^{-1}$, giving more weight to users with more stable losses. We estimate the sample variance $s_{t,u}^2$ from up to 64 recent online log losses. For users with fewer than 5 losses, we use the median available variance in the group. If every member has fewer than 5 losses, we use equal weights.
\mbox{\textbf{Attention}} sets $a_t^u=\exp(\mathbf q_g^\top\mathbf k_u/\sqrt{8})$. The key $\mathbf k_u$ and query $\mathbf q_g$ are 8-dimensional projections of the user's normalized gradient history and the normalized group mean, respectively. We learn both projections on the group's recent labeled records while keeping the adapters fixed.
Table~\ref{tab:adapter-aggregation} reports F1 for the four strategies. While none of the weighted strategies consistently outperforms simple averaging in our experiments, we believe that developing more effective ways to weight user adapters is a promising direction for future work.

\subsection{Effects of the Reassignment Margin}
\method{} moves a user to another group only when that group's adapter reduces the user's recent loss by a fixed amount. The same reduction can be large for a user with low loss and small for one whose loss fluctuates widely. We conduct experiments to explore how scaling the reassignment margin by the mean or standard deviation of a user's recent losses affects prediction performance.
We compare the absolute margin of 0.01 with two variants. \textbf{Relative} divides the loss reduction by the current group's mean loss on the user's recent records and requires the ratio to exceed 0.01, 0.05, or 0.10. \textbf{Standardized} divides the reduction by the standard deviation of losses on those records and tests thresholds of 0.10, 0.25, and 0.50. Table~\ref{tab:reassignment-margin} reports the best result for each rule. The three settings achieve similar F1 scores, and this may be because the reduction in a user's recent loss is often large enough to meet all three thresholds or too small to meet any of them.

\par\pagebreak
\end{document}